\documentclass[11pt,twocolumn]{article}
\usepackage{gdaspaper}   

\hypersetup{colorlinks=true,
            linkcolor=blue,
            urlcolor=blue,
            citecolor=blue}

\gdasVenueDate{AIFB 2026}
\gdasShortTitle{CLV-ID}

\begin{document}

\begin{gdasfrontmatter}
\gdasbanner

\gdastitle{CLV-ID: Cross-Lingual Verification for Detecting AI-Generated Text Forgeries in Multilingual Identity Documents}

\gdasauthors{Gourab Das\,$^{1}$\orcidlink{0009-0009-6804-7255},
             Pavan Kumar C\,$^{1}$\orcidlink{0000-0002-4907-5412},
             Raghavendra Ramachandra\,$^{2}$\orcidlink{0000-0003-0484-3956}}
\vspace{6pt}
\gdasaffil{$^{1}$~Department of Computer Science \& Engineering, Indian Institute of Information Technology Dharwad, India\\
$^{2}$~SAFE Center, Norwegian University of Science and Technology (NTNU), Gjøvik, Norway}
\vspace{3pt}
\gdasemails{gourab.das@iiitdwd.ac.in, pavan@iiitdwd.ac.in, raghavendra.ramachandra@ntnu.no}
\gdasprintlinks

\gdasdivider

\begin{gdasabstract}
\abstractlabel
AI-generated text forgery in identity documents is increasingly difficult to detect because modern generative models can alter text while preserving visual appearance. As a result, pixel-level forensic methods often fail when manipulated text remains visually coherent. This paper presents CLV-ID, a training-free semantic verification framework for multilingual identity documents that checks whether identity fields printed in different scripts remain cross-lingually consistent. CLV-ID combines confidence-aware OCR, controlled phonetic transliteration of the local script, and full-string comparison with the printed English field. Experiments on the multilingual subset of the FantasyID dataset (923 samples) show that CLV-ID achieves 98.37\% accuracy, 98.20\% recall, and 1.49\% HTER. It consistently outperforms representative pixel-based forensic baselines, including TruFor, MMFusion, and FatFormer, under diffusion-based text attacks. CLV-ID applies to documents with redundant cross-script name fields and does not detect symmetric manipulations that alter both scripts consistently. Within this scope, semantic consistency is an effective forensic signal, and CLV-ID serves as a complementary layer in a multi-factor document authentication pipeline rather than replacing pixel-level forensics.
\gdaskeywords{Document forgery detection, Cross-lingual verification, Multilingual OCR}
\end{gdasabstract}
\end{gdasfrontmatter}

\section{Introduction}

Remote identity verification has become central to finance, e-governance, and international mobility. Although digital submission of identity documents improves efficiency, it also increases exposure to fraud, and the identity document remains a core evidential unit in many remote workflows~\cite{digital_identity_fraud2023,aadhaar_security_analysis2023}.

\begin{figure}[!b]
\centering
\subfloat[Arabic ID card]{%
    \includegraphics[width=0.47\linewidth]{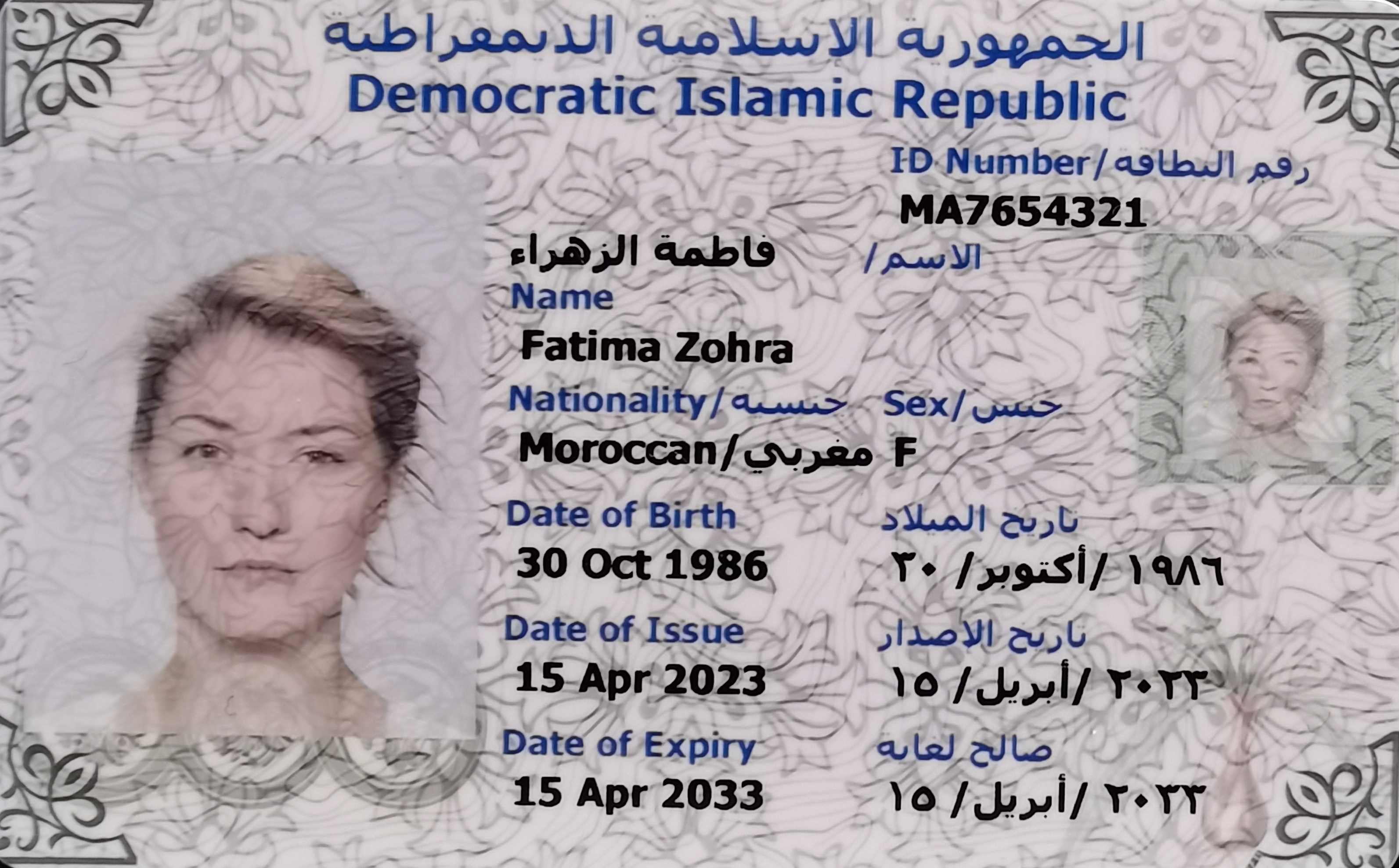}
}
\hfill
\subfloat[Chinese ID card]{%
    \includegraphics[width=0.47\linewidth]{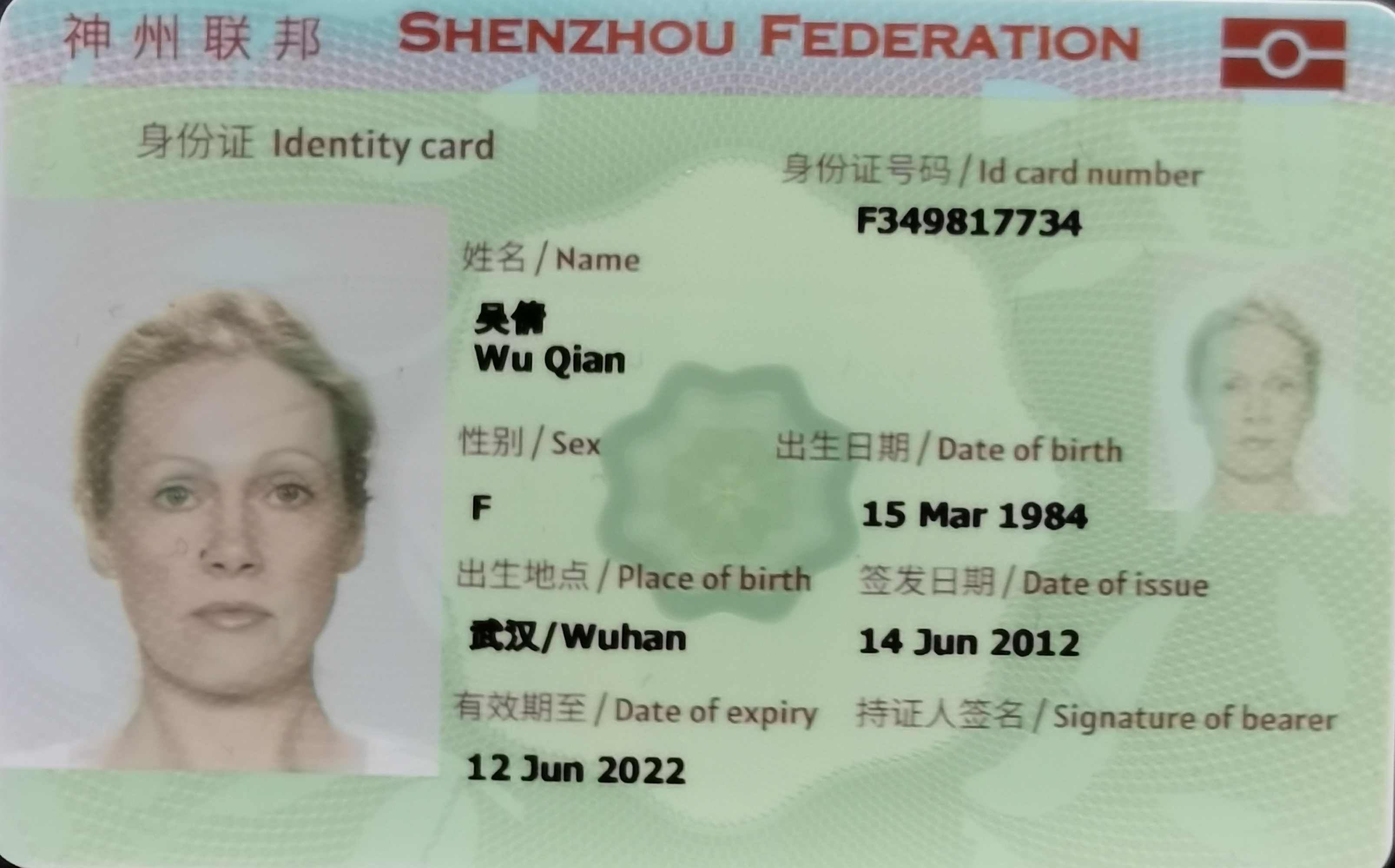}
}

\medskip
\subfloat[Persian ID card]{%
    \includegraphics[width=0.47\linewidth]{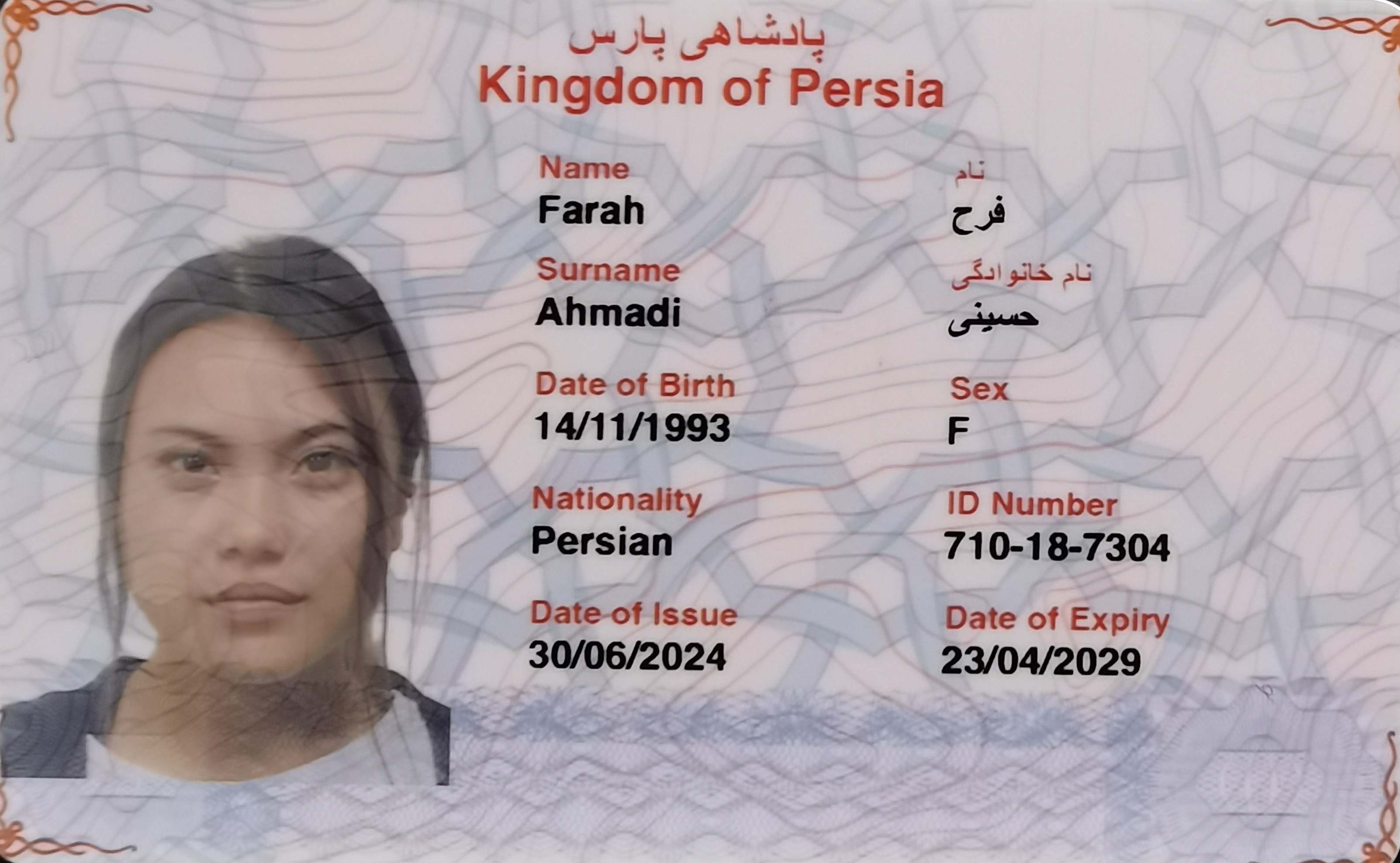}
}
\hfill
\subfloat[Chinese ID card]{%
    \includegraphics[width=0.47\linewidth]{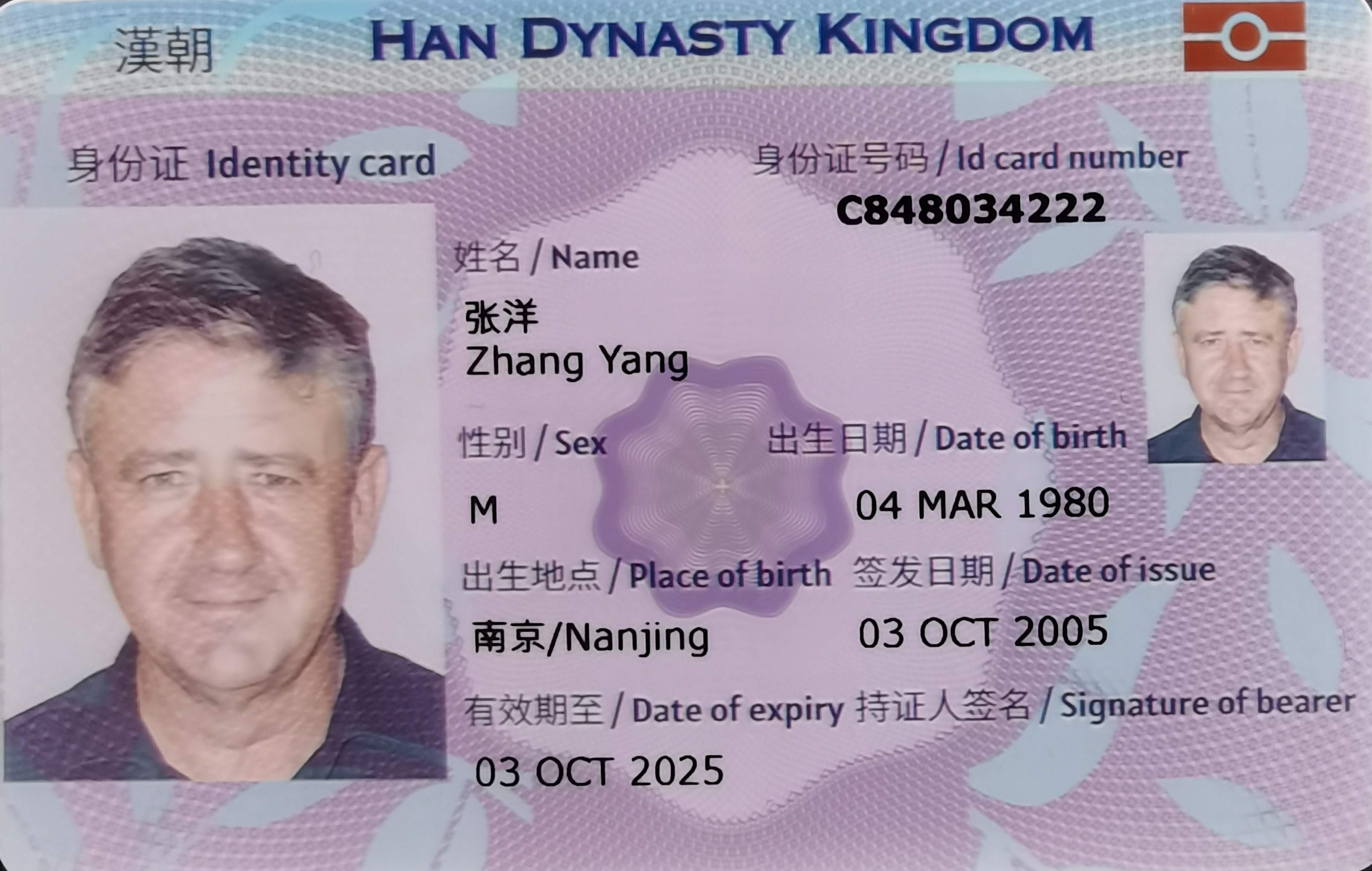}
}

\caption{Multilingual ID card templates from the FantasyID~\cite{fantasyid2025} dataset.}
\label{fig:four_images}
\end{figure}

Traditional document forgery often left visible traces that could be detected by human inspection or classical forensic methods. This assumption is challenged by modern generative models, which can rewrite text or modify identity-related content while preserving visual appearance. Diffusion-based tools such as TextDiffuser~\cite{textdiffuser2024} and identity-editing methods such as FaceShifter~\cite{li2019faceshifter} make manipulated documents appear visually plausible, thereby challenging pixel-level forensic analysis.

\begin{figure*}[!t]
\centering

\begin{subfigure}{0.48\textwidth}
    \centering
    \includegraphics[width=\linewidth]{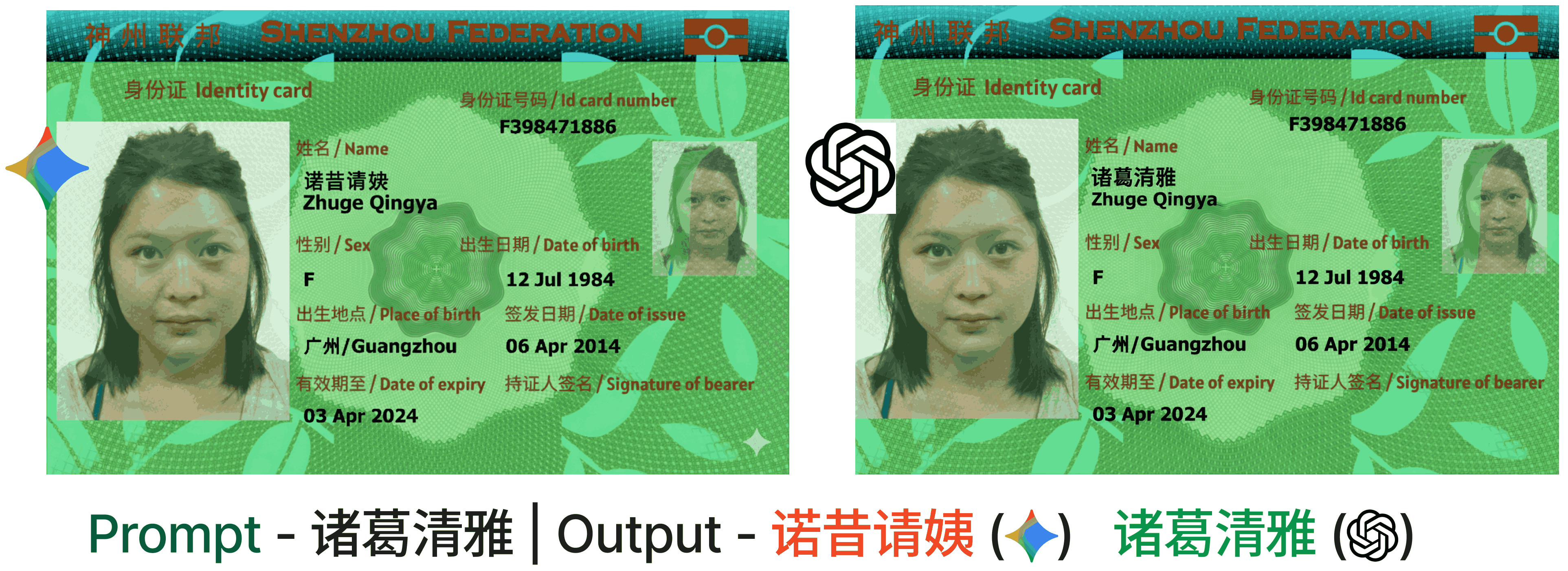}
    \caption{Chinese text inpainting. English text is reproduced correctly; Gemini generates incorrect Chinese characters.}
    \label{fig:genai_chinese}
\end{subfigure}
\hfill
\begin{subfigure}{0.48\textwidth}
    \centering
    \includegraphics[width=\linewidth]{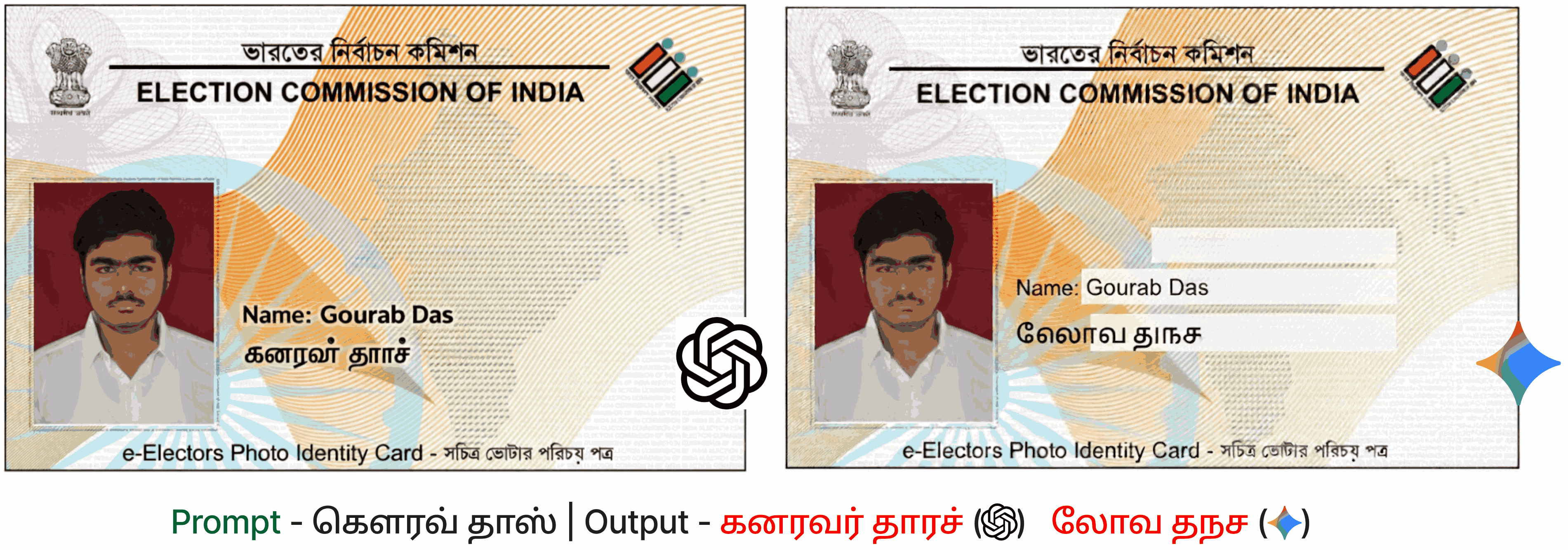}
    \caption{Tamil text inpainting showing malformed and structurally inconsistent glyphs from both models.}
    \label{fig:genai_tamil}
\end{subfigure}

\vspace{0.6em}

\begin{subfigure}{0.98\textwidth}
    \centering
    \includegraphics[width=\linewidth]{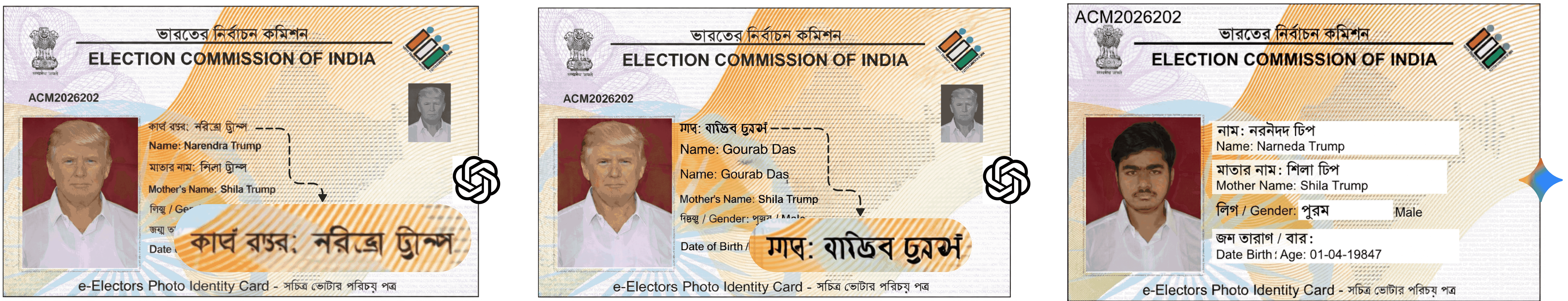}
    \caption{Examples across regional scripts illustrating character overlap, incomplete stroke formation, and typographic distortion within constrained ID fields.}
    \label{fig:genai_overlap}
\end{subfigure}

\caption{Script-dependent limitations of multimodal generative models in ID card text manipulation. While English-language inpainting is reproduced with high fidelity, non-Latin scripts exhibit hallucinated characters, malformed glyphs, and structural inconsistencies.}
\label{fig:genai_comparison}
\end{figure*}

Recent evaluations such as FantasyID~\cite{fantasyid2025} show that existing image- and layout-based systems~\cite{layoutlm2020,trufor2023} struggle with such attacks. At the same time, many multilingual identity documents contain redundant identity fields printed in multiple scripts. As shown in Fig.~\ref{fig:four_images}, the same personal name often appears both in a local script and in English. An edit affecting only one script may therefore preserve visual plausibility while violating cross-script semantic consistency.

To address this gap, we propose CLV-ID, a semantic verification framework for multilingual identity documents. CLV-ID combines symbol-level OCR with controlled large language model parsing to obtain a phonetic transliteration of the local-script name, which is then compared with the printed English field. In this way, forgery detection is formulated as a cross-lingual consistency verification problem rather than a purely visual anomaly detection problem. Unlike prior work focused on visual artefacts or document parsing, this work formulates document forgery detection as a cross-lingual semantic verification problem for multilingual identity documents. Rather than introducing a new architecture, this work presents a forensic formulation and threat model. It also ensures every decision is traceable to a specific cross-script field mismatch, facilitating auditability in document authentication workflows.
Our main contributions are as follows:
\begin{itemize}[leftmargin=*,noitemsep, topsep=0pt, parsep=0pt, partopsep=0pt]
    \item We introduce a semantic consistency verification framework for multilingual identity documents that complements pixel-level forensics within a multi-factor authentication pipeline.
    \item We incorporate confidence-based quality control to filter samples affected by severe print defects.
    \item We design a constrained prompting strategy for stable phonetic transliteration without semantic correction.
    \item We propose a tolerant full-string verification rule that accommodates minor spelling variation while rejecting semantically inconsistent edits.
\end{itemize}

\section{Related Work}
\label{sec:related}

Document forgery detection has traditionally focused on visual artefacts introduced during manipulation. Early methods relied on handcrafted features and classical classifiers~\cite{svm_document_forgery2008}, while later deep models such as ManTra-Net~\cite{mantranet2019} and TruFor~\cite{trufor2023} improved detection by learning manipulation-specific cues from noise residuals, local inconsistencies, and compression artefacts. Transformer-based forensic methods further extended this direction through stronger generalisation and multimodal fusion~\cite{liu2024forgery,triaridis2024exploring}. However, these approaches remain fundamentally tied to pixel-level evidence and are therefore vulnerable when generative models preserve local appearance while altering semantic content.

This limitation has become more pronounced with generative editing tools capable of rewriting document content with high visual plausibility. Methods such as TextDiffuser~\cite{textdiffuser2024} and FaceShifter~\cite{li2019faceshifter}, together with the FantasyID benchmark~\cite{fantasyid2025}, show that diffusion-based manipulations of identity documents can often evade conventional forensic detectors, especially when textual content is altered without obvious pixel-level anomalies. These findings motivate verification strategies that operate beyond visual artefacts.

A related line of research concerns document understanding, where the goal is to extract structured information from document images. Sequence-based recognisers such as CRNN~\cite{crnn2017} and layout-aware transformers such as LayoutLM~\cite{layoutlm2020} have advanced text recognition and field parsing, while multilingual OCR research has improved recognition across diverse writing systems~\cite{yang2025script}. Nevertheless, these methods address recognition and parsing rather than forensic validation of semantic consistency.

Multilingual identity documents provide an additional signal through redundant name fields printed in both a local script and an English (Romanised) form. Exploiting this redundancy requires reliable text extraction and controlled transliteration. Large language models can support cross-lingual reasoning and Romanisation when appropriately constrained~\cite{jaavid2024romansetu}, whereas datasets such as MIDV-500~\cite{midv500_2019} focus primarily on capture and recognition quality rather than adversarial semantic manipulation. Moreover, current multimodal generative systems show a marked asymmetry between English and non-Latin scripts: English inpainting is often visually plausible, whereas non-Latin scripts frequently contain malformed glyphs or structurally implausible renderings under constrained document layouts, as illustrated in Fig.~\ref{fig:genai_comparison}. This makes cross-script inconsistency a useful forensic cue even when the edited document appears visually coherent.

Against this background, CLV-ID addresses a gap not covered by existing document forensics, document understanding, or multilingual OCR benchmarks. Rather than detecting visual artefacts or merely extracting text, it verifies the semantic consistency between cross-script identity fields and uses this constraint as a forensic signal for AI-generated text forgery detection.

\section{Threat Model and Problem Formulation}
\label{sec:threat_model}

\subsection{Threat Model and Assumptions}

We consider AI-driven text manipulation in multilingual identity documents submitted in digital form. Let \(I\) denote a document image and \(I^{*}\) its manipulated version. The attacker is assumed to have access to modern generative tools capable of altering identity fields while preserving visual appearance, thereby weakening pixel-level forensic cues.

In this work, we focus on manipulations affecting the \emph{name field}, which in many multilingual identity documents is printed both in a local script and in an English (Romanised) form. CLV-ID assumes the presence of such \textbf{cross-script redundancy}. For a bona fide document, let the local-script name be \(N_{\mathrm{loc}}\) and the English name be \(N_{\mathrm{eng}}\). These two fields are expected to encode the same identity string up to minor transliteration variation, such that
$\mathcal{T}(N_{\mathrm{loc}}) \approx N_{\mathrm{eng}}$,
where \(\mathcal{T}(\cdot)\) denotes a phonetic mapping and the approximation reflects minor spelling ambiguity.

The primary threat model considered here is \textbf{asymmetric manipulation}, in which the attacker alters the name in one script while leaving the corresponding field in the other script unchanged. Such attacks preserve visual plausibility but violate cross-script semantic consistency. We also acknowledge the stronger case of \textbf{symmetric manipulation}, where both script fields are altered consistently. CLV-ID is not explicitly designed to detect perfectly consistent symmetric forgeries, which lie outside the main threat scope.

\subsection{Problem Formulation}

Given a document image \(I\), the goal is to determine whether its identity fields remain semantically consistent after possible manipulation. Let \(N_{\mathrm{eng}}\) denote the extracted English name, and let
$N_{\mathrm{trans}}=\mathcal{T}(N_{\mathrm{loc}})$
denote the phonetic transliteration of the local-script name. Verification is formulated as
\begin{equation}
C(I) =
\begin{cases}
\text{Bona fide}, & \text{if } D(N_{\mathrm{eng}}, N_{\mathrm{trans}}) \leq \tau, \\
\text{Forgery}, & \text{otherwise},
\end{cases}
\label{eq:problem}
\end{equation}
where \(D(\cdot,\cdot)\) is a string-level dissimilarity measure and \(\tau\) is a tolerance threshold accounting for minor OCR and transliteration variation.

Unlike conventional document forensics, which seek visual artefacts in \(I\), this formulation evaluates a \textbf{semantic consistency constraint} between redundant identity fields. It is therefore applicable only when reliable cross-script redundancy is present.

\subsection{Scope and Limitations}

The proposed framework is intended for multilingual identity documents that contain redundant name fields across scripts. It assumes that at least one script field remains unaltered or is inconsistently manipulated. Perfectly consistent symmetric attacks may satisfy the constraint in Eq.~(\ref{eq:problem}) and therefore evade detection.

In such a case, if the attacker produces manipulated fields \(N_{\mathrm{loc}}^{*}\) and \(N_{\mathrm{eng}}^{*}\) such that
$\mathcal{T}(N_{\mathrm{loc}}^{*}) \approx N_{\mathrm{eng}}^{*}$,
the forgery may remain undetected by CLV-ID. Such attacks are harder than they look. They need visually plausible editing. They also need accurate phonetic agreement across scripts, inside a fixed document layout. Current generative models struggle with the second part. In a controlled test of 200 inpainting attempts, English fields were reproduced correctly 98\% of the time~\cite{das2026forgeries}. Chinese fields succeeded only 12\% of the time. Bengali fields succeeded just 6\% of the time. These numbers measure glyph validity, not phonetic match to a paired English field. A symmetric attack needs both. So the true success rate against CLV-ID is likely lower still.

CLV-ID should therefore be understood as a \emph{semantic verification layer} that complements, rather than replaces, pixel-level forensic analysis. In practice, it is best deployed within a multi-factor document authentication pipeline.

\medskip
\noindent
\textbf{Design implication.} Based on this formulation, CLV-ID exploits cross-script redundancy as a forensic signal for detecting AI-generated text forgeries that remain visually plausible but semantically inconsistent.
\section{CLV-ID: Cross-Lingual Verification for Identity Documents}
\label{sec:methodology}

\begin{figure*}[!t]
\centering
\includegraphics[width=\textwidth]{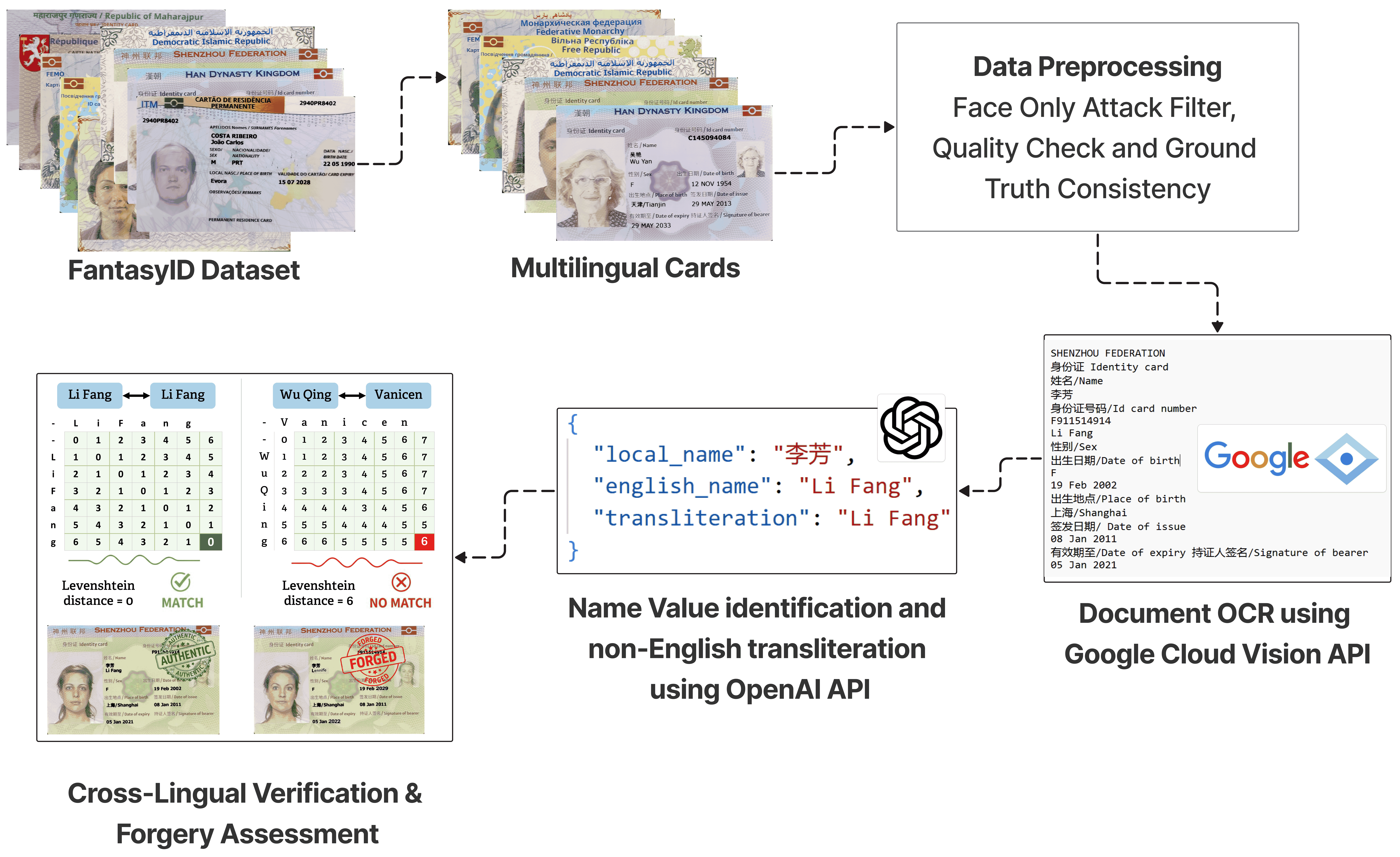}
\caption{Overview of the proposed CLV-ID framework.}
\label{fig:arch}
\end{figure*}

Guided by the formulation in Section~\ref{sec:threat_model}, CLV-ID implements Eq.~(\ref{eq:problem}) in three stages: (i) text extraction, (ii) controlled field extraction and transliteration, and (iii) full-string cross-lingual verification. This is also illustrated in Fig.~\ref{fig:arch}.

\subsection{Stage 1: Text Extraction}

Given an input document image \(I\), the OCR engine extracts an ordered sequence of symbols
$\mathcal{S} = \{s_1, s_2, \ldots, s_K\}$,
where each symbol \(s_i\) has confidence \(c_i \in [0,1]\). Adjacent symbols are grouped into a word \(w\), whose confidence is defined as
\begin{equation}
C(w) = \frac{1}{|w|}\sum_{s_i \in w} c_i,
\label{eq:word_conf}
\end{equation}
where \(|w|\) is the number of symbols in \(w\).

These confidences are retained only for quality control, for example to identify severe print defects or ink spill, and are not used directly for the final decision. The output of this stage is the raw OCR transcript \(T_{\mathrm{raw}}\) together with associated confidence information.

\subsection{Stage 2: Controlled Field Extraction and Transliteration}

The second stage extracts the identity fields required for verification and converts the local-script name into a Romanised form for comparison with the printed English field. The language model is constrained to act as a parser rather than a generative editor. Specifically, it must: (i) extract the local-script name exactly as printed, (ii) copy the English name verbatim, and (iii) produce a phonetic transliteration of the local-script field only.

\subsubsection{Controlled prompting}

OpenAI \texttt{gpt-4o-mini} is queried with temperature \(T=0\) to reduce output variability. Although strict determinism is not guaranteed, this setting yields stable structured outputs in practice. The model is restricted to return only:
\begin{itemize}
    \item \texttt{local\_name}: the local-script name as printed;
    \item \texttt{english\_name}: the English name copied verbatim;
    \item \texttt{transliteration}: an ASCII Romanisation derived only from \texttt{local\_name}.
\end{itemize}

The following prompt is used:
\begin{quote}\ttfamily\raggedright
Extract person name fields exactly as printed.  
Do not infer or correct.  
Copy the English name verbatim.  
Produce ASCII transliteration from local\_name only.  
Return JSON: \{local\_name, english\_name, transliteration\}.  

Text: <T\_raw>.
\end{quote}

Let the extracted English name be \(N_{\mathrm{eng}}\), and let the transliterated local-script name be \(N_{\mathrm{trans}}\). These two strings are used for verification.

\subsection{Stage 3: Full-String Cross-Lingual Verification}

The final stage checks whether \(N_{\mathrm{eng}}\) and \(N_{\mathrm{trans}}\) are compatible as two renderings of the same identity string. Both are first normalised by lowercasing, removing punctuation, and compressing whitespace, yielding the normalised forms
$\widetilde{N}_{\mathrm{eng}}$ and $\widetilde{N}_{\mathrm{trans}}$,
respectively.

\subsubsection{Full-string comparison}

CLV-ID compares the full normalised English field and the full normalised transliteration using Levenshtein edit distance: $d=\mathrm{LD}\!\left(\widetilde{N}_{\mathrm{eng}},\widetilde{N}_{\mathrm{trans}}\right)$, where $\mathrm{LD}(\cdot,\cdot)$ denotes the Levenshtein edit distance and $d$ is the mismatch score.

Unlike prefix-based or truncated matching, this evaluates the complete name in both fields and therefore remains sensitive to suffix edits and partial substitutions. A tolerance threshold \(\tau\) accounts for minor spelling variation, transliteration ambiguity, and OCR noise; in this work, \(\tau = 2\).

\subsubsection{Verification decision}

The document is classified as
\begin{equation}
C(I)=
\begin{cases}
\text{Bona fide}, & \text{if } \mathrm{LD}\!\left(\widetilde{N}_{\mathrm{eng}}, \widetilde{N}_{\mathrm{trans}}\right) \leq \tau,\\[4pt]
\text{Forgery}, & \text{otherwise},
\end{cases}
\label{eq:decision}
\end{equation}
which operationalises Eq.~(\ref{eq:problem}). Since a valid multilingual document should preserve the complete identity string across scripts, partial agreement is insufficient.

\subsection{Algorithmic Summary}

Algorithm~\ref{alg:clv_id} summarises the CLV-ID verification procedure.

\begin{algorithm}[!t]
\caption{CLV-ID verification algorithm}
\label{alg:clv_id}
\begin{algorithmic}[1]
\State \textbf{Input:} Document image \(I\), tolerance threshold \(\tau\)
\State \textbf{Output:} Class label \(C(I) \in \{\text{Bona fide}, \text{Forgery}\}\)

\State \(T_{\mathrm{raw}} \leftarrow \mathrm{OCR}(I)\)
\State \(\{N_{\mathrm{loc}}, N_{\mathrm{eng}}, N_{\mathrm{trans}}\} \leftarrow \mathrm{LLMParse}(T_{\mathrm{raw}})\)
\State \(\widetilde{N}_{\mathrm{eng}} \leftarrow \mathrm{Normalise}(N_{\mathrm{eng}})\)
\State \(\widetilde{N}_{\mathrm{trans}} \leftarrow \mathrm{Normalise}(N_{\mathrm{trans}})\)
\State \(d \leftarrow \mathrm{LD}(\widetilde{N}_{\mathrm{eng}}, \widetilde{N}_{\mathrm{trans}})\)

\If{\(d \leq \tau\)}
    \State \textbf{return} Bona fide
\Else
    \State \textbf{return} Forgery
\EndIf
\end{algorithmic}
\end{algorithm}
\section{Experiments and Results}
\label{sec:experiments}

This section evaluates the performance of CLV-ID on multilingual identity documents. We describe the dataset used, the filtration procedures applied to ensure forensic validity, the implementation details, and the results under strict and flexible verification protocols. A comparison with established forensic models is also presented. 

\subsection{FantasyID Multilingual Subset}

Experiments were carried out on the multilingual portion of the FantasyID dataset~\cite{fantasyid2025}, which contains identity card templates rendered in a combination of local scripts and their English transliterations. For the present study, all cards containing both scripts were extracted, covering six templates: Arabic, Chinese (two variants), Persian, Russian, and Ukrainian. This produced a raw set of 1,464 samples, containing both authentic documents and diffusion based inpainting attacks targeting the identity fields.


\subsection{Data Filtration and Quality Control}

The raw dataset includes several cases that are unsuitable for semantic verification. To avoid biasing performance estimates, we applied a three-stage filtration process summarised in Table~\ref{tab:dataset_filtering}.


\begin{table*}[!t]
\centering
\caption{Dataset distribution before and after filtration. GT errors include mislabelled samples (Arabic, Persian, Chinese) and mismatched cross-script name pairs across the Russian and Ukrainian templates.}
\label{tab:dataset_filtering}
\vspace{2pt}
\renewcommand{\arraystretch}{1.3}

\begin{tabular}{
|p{1.8cm}
|>{\centering\arraybackslash}p{1.6cm}
|>{\centering\arraybackslash}p{1.6cm}
|>{\centering\arraybackslash}p{1.6cm}
|>{\centering\arraybackslash}p{2.3cm}
|>{\centering\arraybackslash}p{1.6cm}|}
\hline
\textbf{Template} & \textbf{Total Raw} & \textbf{Excl. Face}
& \textbf{Excl. Spill} & \textbf{Excl. GT Error} & \textbf{Final Set} \\
\hline
Arabic     & 273 & -- & -- & 12              & 261 \\
Chinese    & 303 & -- & 21 & 3               & 279 \\
Chinese2   & 245 & 64 & -- & --              & 181 \\
Persian    & 220 & -- & -- & 18              & 202 \\
Russian    & 204 & -- & -- & 204$^\dagger$   & 0 \\
Ukrainian  & 219 & -- & -- & 219$^\dagger$   & 0 \\
\hline
\textbf{TOTAL} & \textbf{1,464} & \textbf{64} & \textbf{21}
& \textbf{456} & \textbf{923} \\
\hline
\end{tabular}

\vspace{2mm}
\begin{minipage}{\textwidth}
\footnotesize
$^\dagger$ Template excluded due to mismatched cross-script name pairs in the ground truth, not a limitation of semantic verification.
\end{minipage}

\end{table*}

\subsubsection{Removal of Non-Textual Attacks}

A portion of the ``Chinese2'' set contains attacks limited to facial regions, with no modification to text fields. Since CLV-ID evaluates semantic consistency rather than image-level artefacts, these 64 samples were removed to prevent inflating the reported true negative rate.

\subsubsection{Confidence-Based Detection of Ink Spill Defects}

\begin{figure}[!t]
\centering
\begin{subfigure}{0.45\linewidth}
    \centering
    \includegraphics[width=\linewidth]{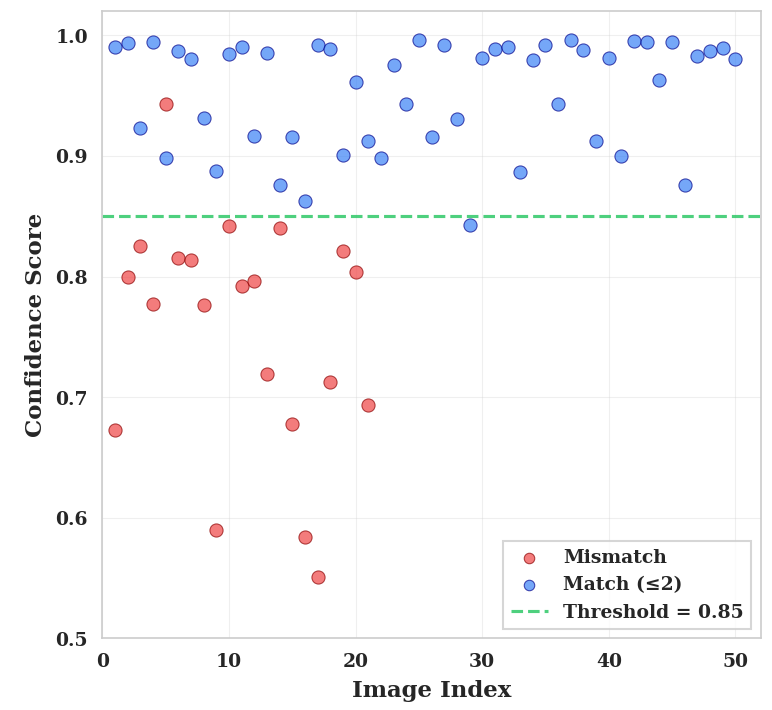}
    \caption{Local script confidence}
\end{subfigure}
\hfill
\begin{subfigure}{0.45\linewidth}
    \centering
    \includegraphics[width=\linewidth]{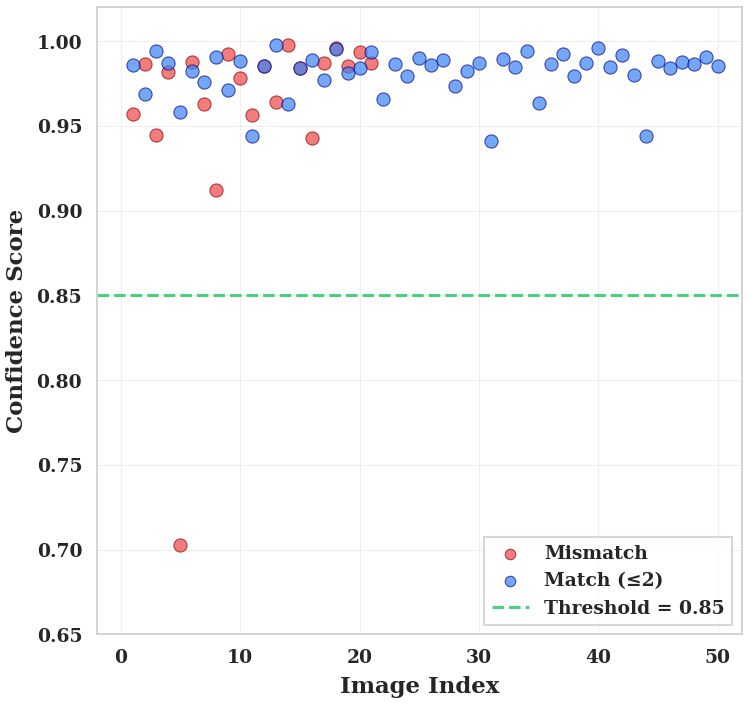}
    \caption{English script confidence}
\end{subfigure}
\caption{Minimum confidence distribution for Chinese ID cards. Local script degradation (left) produces a marked drop below $0.85$, while English text (right) retains high confidence.}
\label{fig:conf_distributions}
\end{figure}

Inspection of Chinese cards revealed that some authentic samples contained heavy spill artefacts that obscured the local script. Rejecting such documents solely on semantic grounds would be misleading. To establish an objective filter, we analysed the minimum word confidence $C_{\min}$ of the local name fields. The distributions in Fig.~\ref{fig:conf_distributions} show a clear separation, with defective samples consistently falling below a threshold of $0.85$.

Of the 21 visually affected cards, 20 fell below this threshold. Only one semantically valid sample was removed as a borderline case. Applying this criterion produced a clean subset without introducing semantic bias.

\subsubsection{Ground Truth Consistency}

A further validation step examined whether the printed English field and the local script were consistent in authentic cards. Two distinct categories of inconsistency were identified.

The first category comprises outright mislabelling, found primarily in Arabic and Persian samples, where the English name and local script referred to different individuals entirely. These are straightforward dataset preparation errors with no ambiguity.

The second category, observed in Russian and Ukrainian cards, revealed a ground-truth pairing issue. In genuine identity documents, both script fields encode the same complete name. A bona fide document must therefore satisfy
$\bigl|\,|N'_{\mathrm{eng}}| - |N'_{\mathrm{trans}}|\,\bigr| \leq \delta$, 
where $|N'_{\text{eng}}|$ and $|N'_{\text{trans}}|$ represent the character lengths of the normalised English and local script name fields respectively, and $\delta$ is a small tolerance for minor transliteration variation. Across the Russian and Ukrainian templates, this condition was violated consistently. It was not only noticed in isolated outliers but across the majority of nominally authentic samples. Templates exhibiting such pervasive length mismatch reflect a ground-truth pairing error in the dataset, not a limitation of the cross-script correspondence assumption underlying CLV-ID. All 204 Russian and 219 Ukrainian samples were therefore excluded entirely.

In total, 541 samples were removed across all templates through the three filtration stages. Of the 1,464 raw multilingual samples,
923 (63.0\%) satisfy the cross-script redundancy assumption required
for semantic verification; this coverage figure delimits the
operating scope of CLV-ID rather than a favourable selection of easy
cases. The final evaluation set comprises \textbf{923 documents} (containing 256 bona fide and 667 forged samples) drawn from four templates: Arabic, Chinese, Chinese2, and Persian.

\subsection{Implementation Details}

Experiments were conducted on a workstation with an Intel Core i7-13700HX CPU, 32~GB RAM, and an NVIDIA RTX 4070 Laptop GPU. OCR was performed using Google Cloud Vision, and semantic parsing used OpenAI's \texttt{gpt-4o-mini}. LLM calls were executed with temperature $0$, top-$p=1.0$, and a fixed sampling seed, which improves output stability across runs. Exact reproducibility remains dependent on the underlying model infrastructure.

\subsection{Verification Results}

We report results under two Levenshtein thresholds: a strict protocol with $\tau = 0$ and a flexible protocol with $\tau = 2$, summarised in Table~\ref{tab:results_metrics}.

\begin{table*}[!t]
\centering
\renewcommand{\arraystretch}{1.5}
\caption{Performance of CLV-ID on the multilingual evaluation set (256 bonafide and 667 attack samples). Attack samples are treated as the positive class.}
\label{tab:results_metrics}
\begin{tabular}{|l|c|c|c|c|c|c|c|}
\hline
\textbf{Threshold} & \textbf{Accuracy} & \textbf{Precision} & \textbf{Recall} & \textbf{F1} & \textbf{HTER} & \textbf{FAR} & \textbf{FRR} \\
\hline
Strict ($\tau=0$)   & 97.29\% & 96.39\% & \textbf{100.00\%} & 98.16\% & 4.88\% & \textbf{0.00\%} & 9.77\% \\
Flexible ($\tau=2$) & \textbf{98.37\%} & \textbf{99.54\%} & 98.20\% & \textbf{98.87\%} & \textbf{1.49\%} & 1.80\% & \textbf{1.17\%} \\
\hline
\end{tabular}
\end{table*}

The strict protocol achieves a zero false acceptance rate, detecting every attack sample, but its requirement for exact character agreement leads to a higher false rejection rate of 9.77\%. These errors arise from benign transliteration differences rather than genuine forgery. The flexible protocol reduces this rejection rate substantially to 1.17\%, raising precision from 96.39\% to 99.54\% and lowering the Half Total Error Rate from 4.88\% to 1.49\%. A small increase in false acceptances to 1.80\%, corresponding to a marginal drop in recall to 98.20\%, reflects the tolerance window, but overall the flexible setting provides the best balance for operational use.




\subsection{Comparison with State of the Art}

We compare CLV-ID with three representative document forgery detection models: 
TruFor~\cite{trufor2023}, MMFusion~\cite{triaridis2024exploring}, and FatFormer~\cite{liu2024forgery}, on the identical filtered evaluation set of 923 samples. Quantitative results are reported in Table~\ref{tab:sota_comparison}. These methods are designed to detect image-level manipulations by analysing pixel inconsistencies, noise residuals, and cross-modal artefacts. As such, they are highly effective in identifying conventional forgeries such as splicing, compression anomalies, or noise-level discrepancies. 

\begin{table*}[!t]
\centering
\caption{Comparison with state-of-the-art methods on the multilingual subset (256 bonafide, 667 attack) of FantasyID~\cite{fantasyid2025} under the flexible protocol ($\tau=2$).}
\label{tab:sota_comparison}
\setlength{\tabcolsep}{8pt}
\renewcommand{\arraystretch}{1.1}
\begin{tabular}{|l|c|c|c|c|c|}
\hline
\textbf{Method} & \textbf{ACC} & \textbf{F1} & \textbf{FPR} & \textbf{FNR} & \textbf{HTER} \\
\hline
TruFor~\cite{trufor2023} & 56.3 & 57.8 & 4.7 & 58.6 & 31.7 \\
\hline
MMFusion~\cite{triaridis2024exploring} & 66.8 & 70.8 & 3.9 & 44.4 & 24.1 \\
\hline
FatFormer~\cite{liu2024forgery} & 34.0 & 19.5 & 6.3 & 88.9 & 47.6 \\
\hline
\textbf{CLV-ID (Proposed)} & \textbf{98.37} & \textbf{98.87} & \textbf{1.17} & \textbf{1.80} & \textbf{1.49} \\
\hline
\end{tabular}
\end{table*}

However, the manipulation scenario considered in this work differs fundamentally. Diffusion-based text editing can alter document content while preserving low-level visual statistics, thereby reducing or eliminating the pixel-level traces on which these models rely. In this setting, the task shifts from detecting visual artefacts to verifying the semantic consistency of the document content.

Under this evaluation protocol, pixel-based methods exhibit high false negative rates, reaching 58.6\% for TruFor and 88.9\% for FatFormer on the considered dataset. This behaviour is consistent with their design, as they are not explicitly trained to capture cross-lingual or semantic inconsistencies.

In contrast, CLV-ID operates on a different principle by evaluating the cross-script relationship between redundant identity fields. By enforcing a semantic consistency constraint, the proposed method is able to detect manipulations that remain visually plausible but are logically inconsistent. As a result, CLV-ID achieves substantially lower error rates in this specific setting.

It is important to note that this comparison is inherently cross-paradigm. Pixel-level forensic models and semantic verification approaches address complementary aspects of document authenticity. In practical deployments, combining both types of methods is likely to provide a more robust defence against a broader range of forgery attacks. This highlights a previously underexplored failure mode of pixel-level forensics, where semantically inconsistent yet visually coherent manipulations remain undetected.

\section{Ablation Studies}
\label{sec:ablation}

The CLV-ID pipeline combines several components that influence performance: confidence based pre filtering, OCR selection, and the conversion of local script to a Romanised form. This section investigates the contribution of each element and provides evidence for the design choices adopted in the final system.

\subsection{Limitations of Confidence Based Classification}

\begin{figure*}[!t]
    \centering
    \setlength{\tabcolsep}{2pt}
    \renewcommand{\arraystretch}{0.7}
    \begin{tabular}{cccc}

        \includegraphics[width=0.24\textwidth]{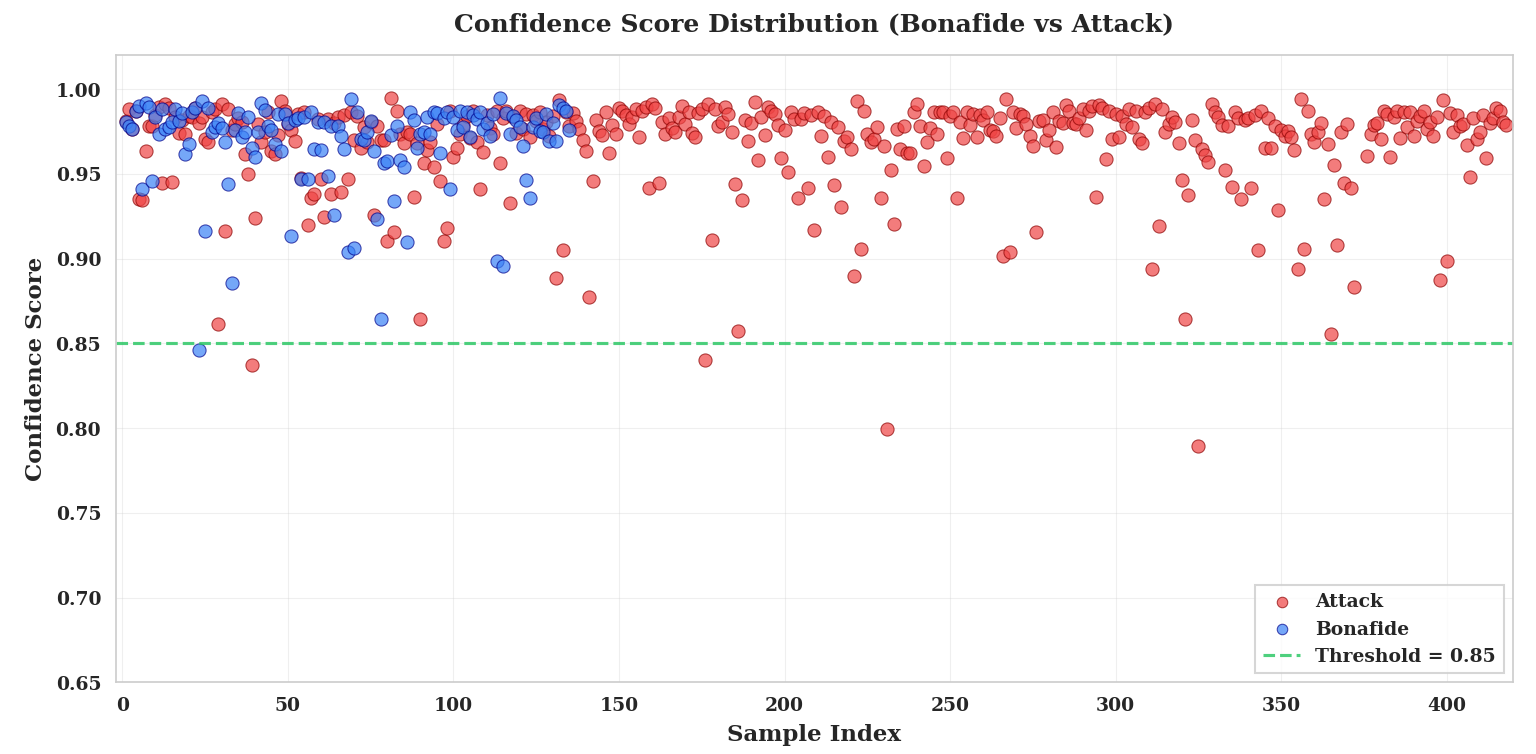} &
        \includegraphics[width=0.24\textwidth]{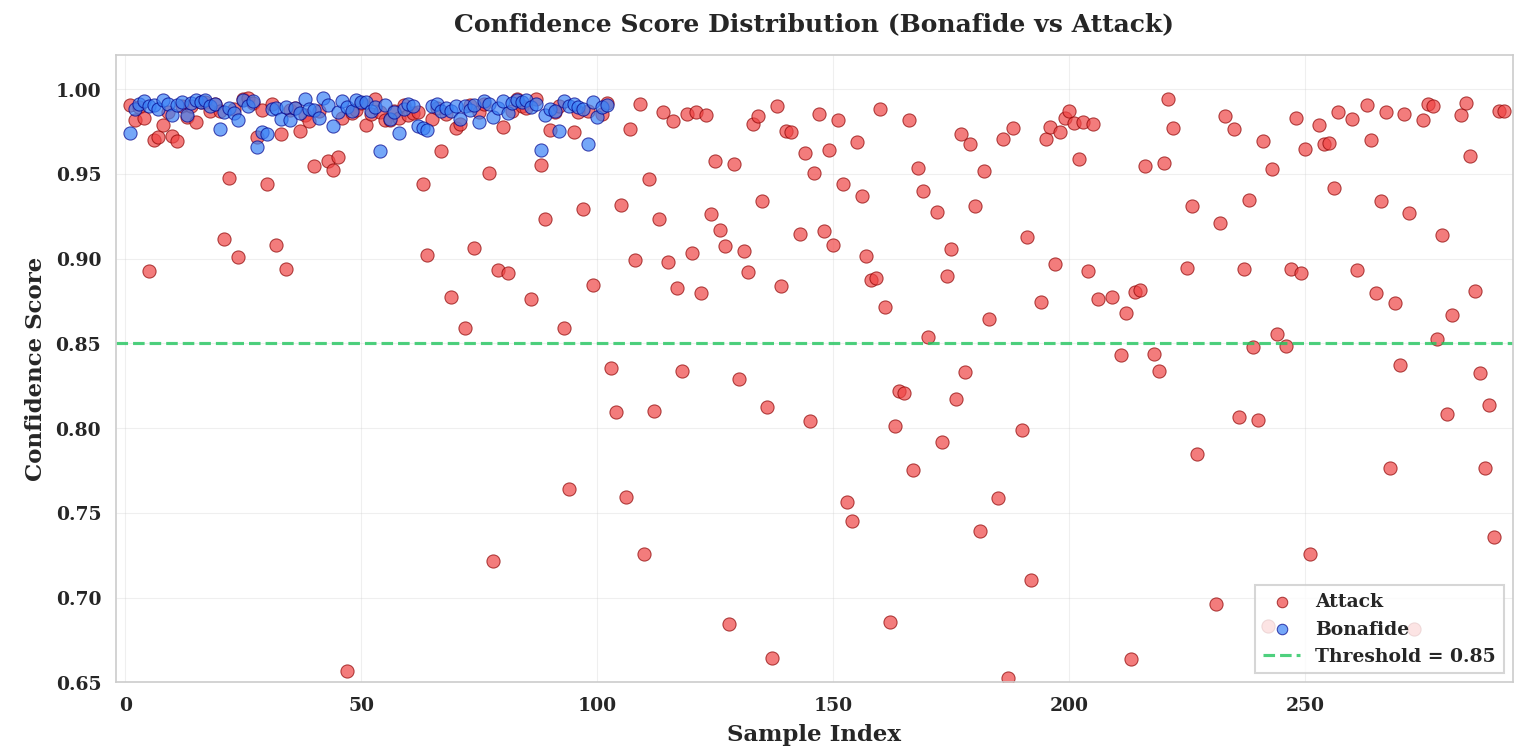} &
        \includegraphics[width=0.24\textwidth]{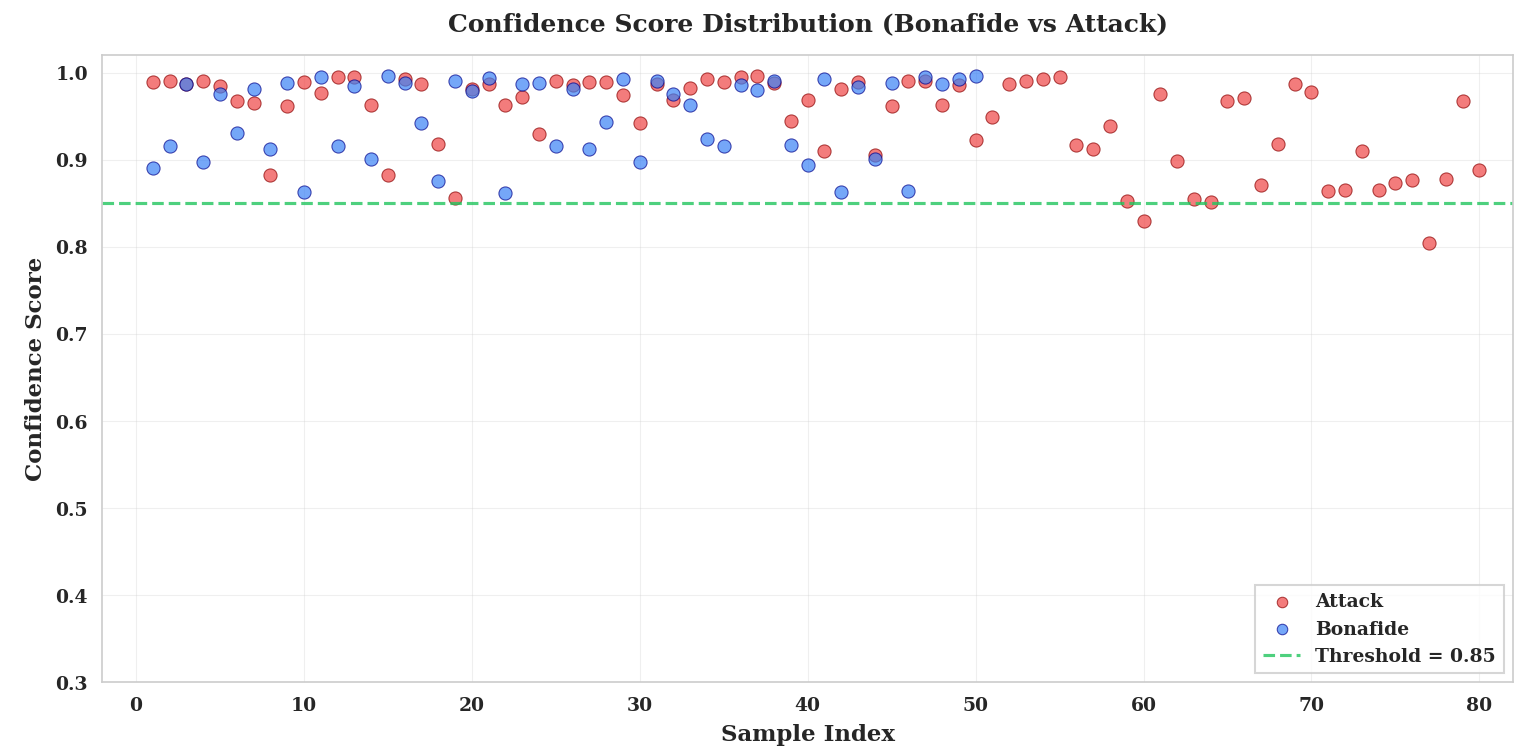} &
        \includegraphics[width=0.24\textwidth]{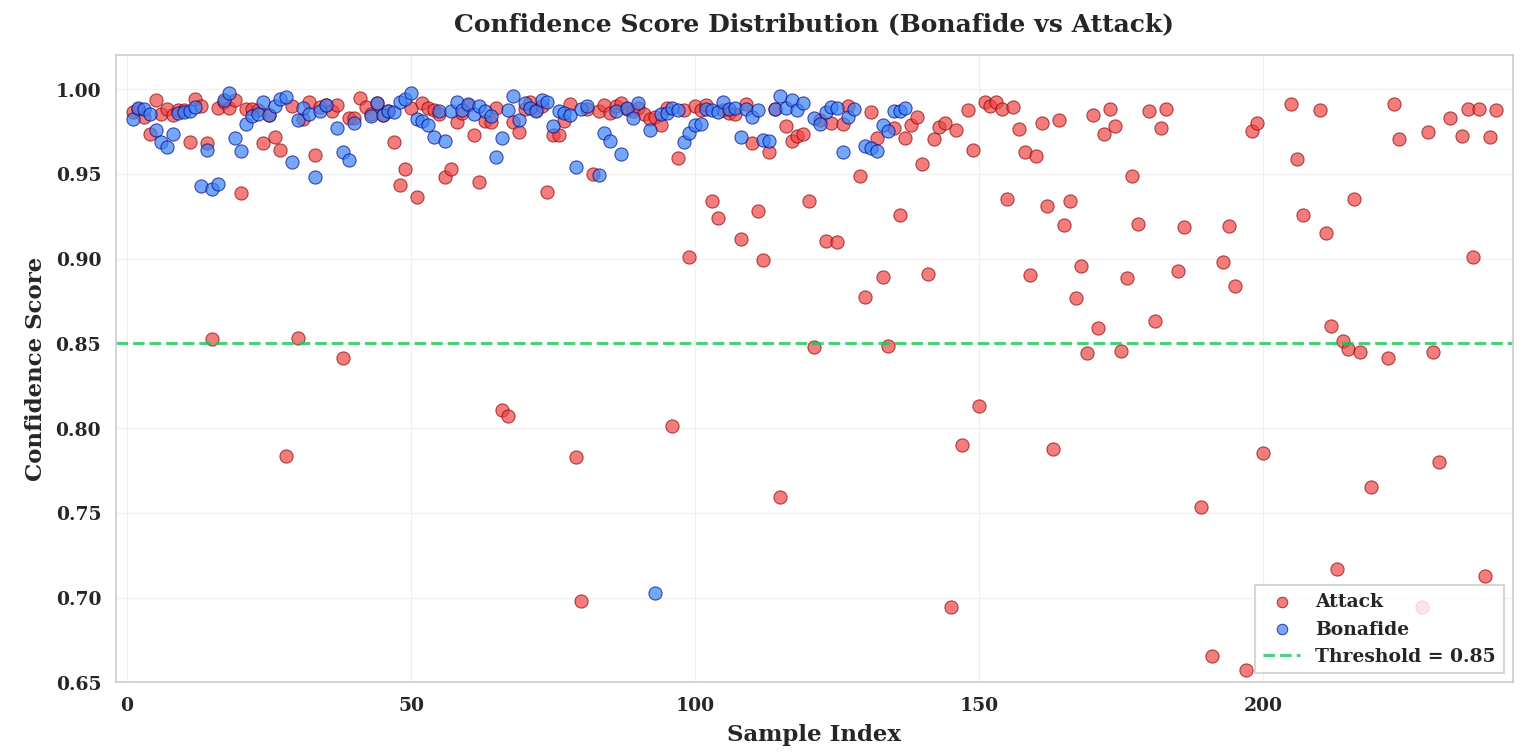} \\
        \scriptsize (a) Arabic Local &
        \scriptsize (b) Arabic English &
        \scriptsize (c) Chinese Local &
        \scriptsize (d) Chinese English \\

        \includegraphics[width=0.24\textwidth]{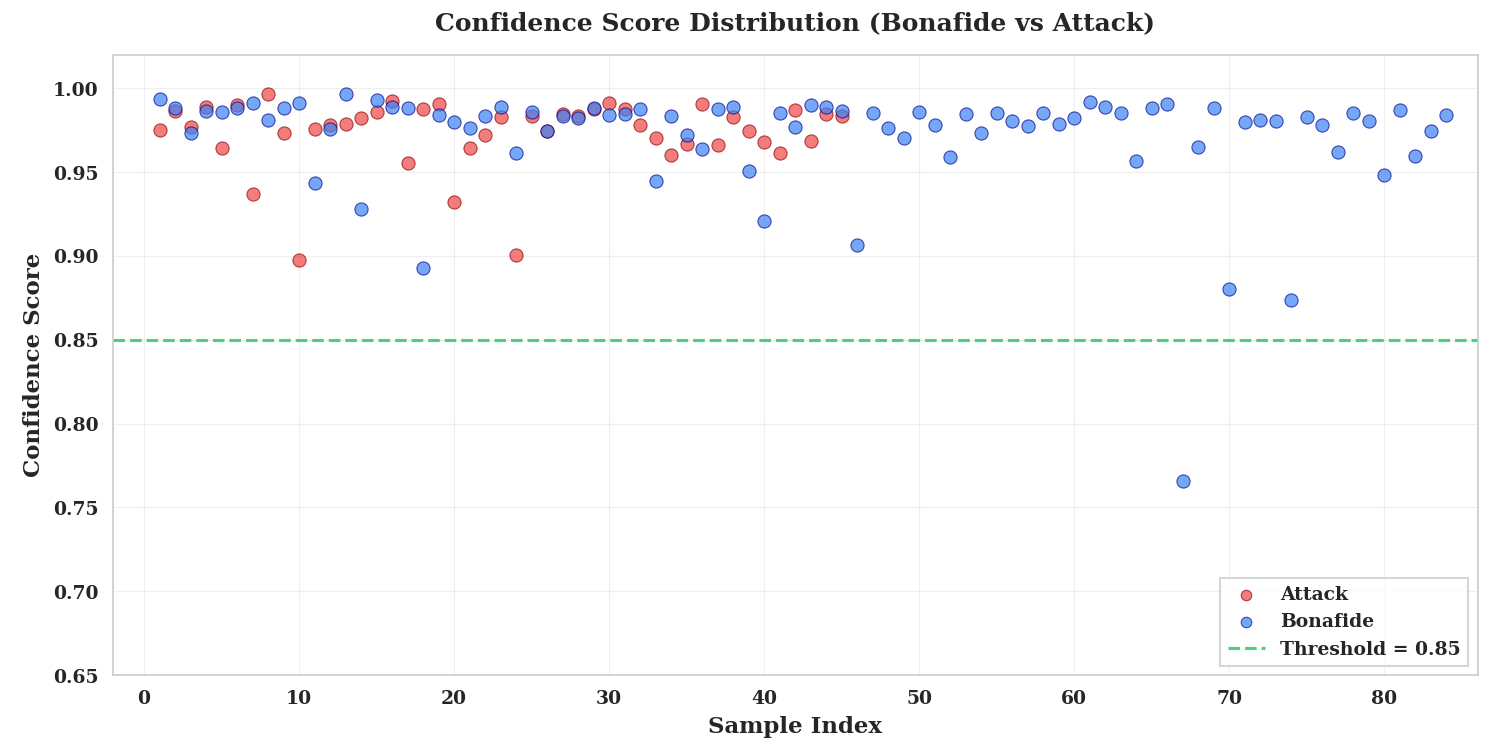} &
        \includegraphics[width=0.24\textwidth]{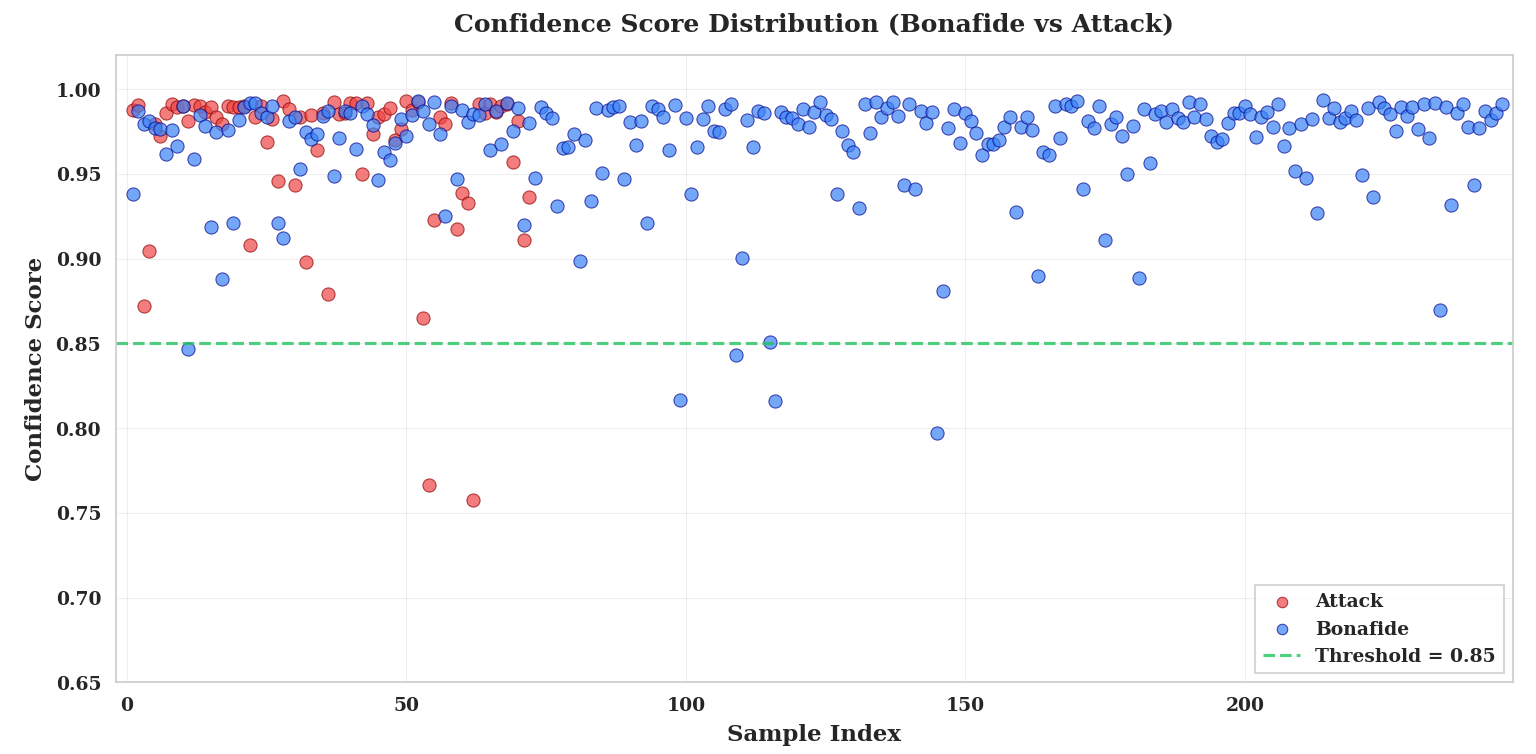} &
        \includegraphics[width=0.24\textwidth]{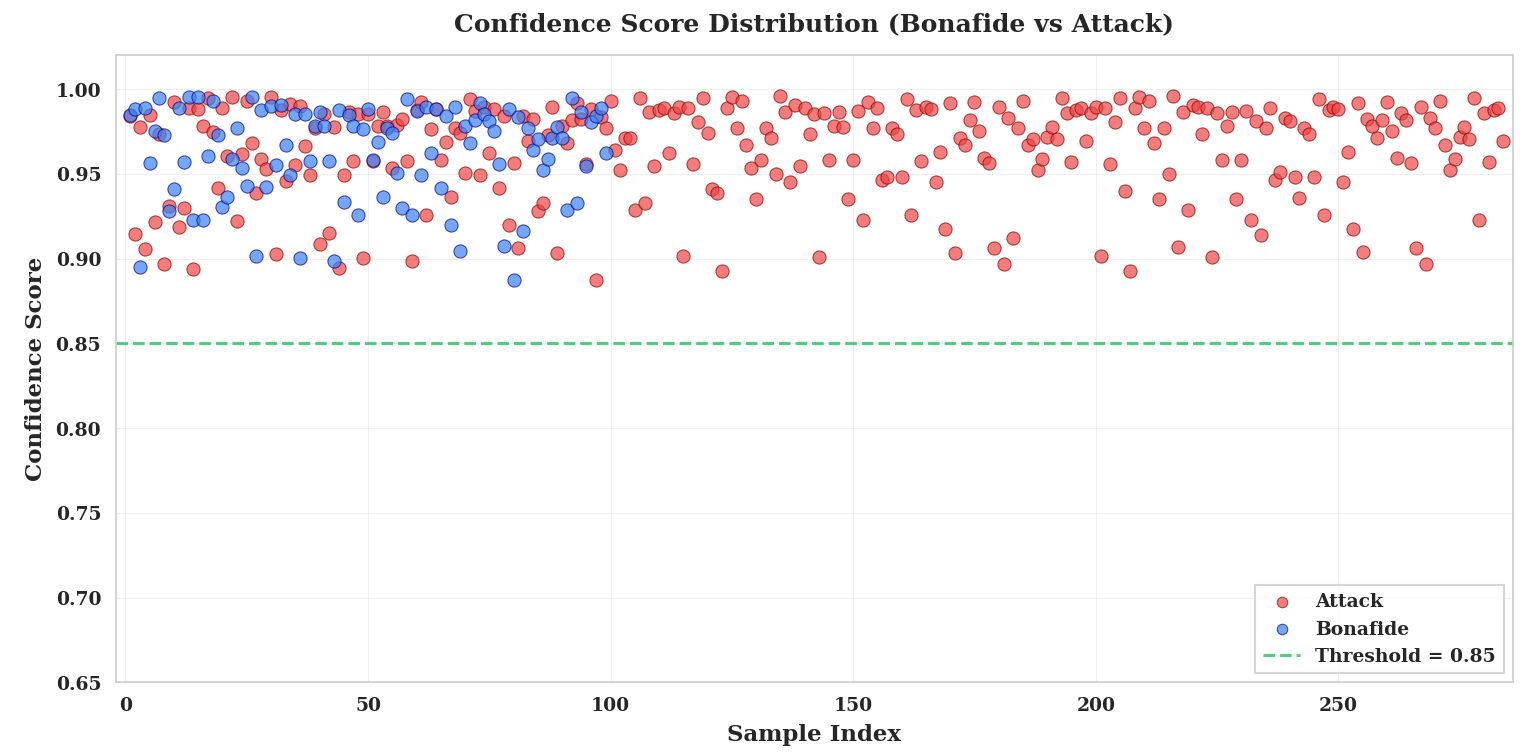} &
        \includegraphics[width=0.24\textwidth]{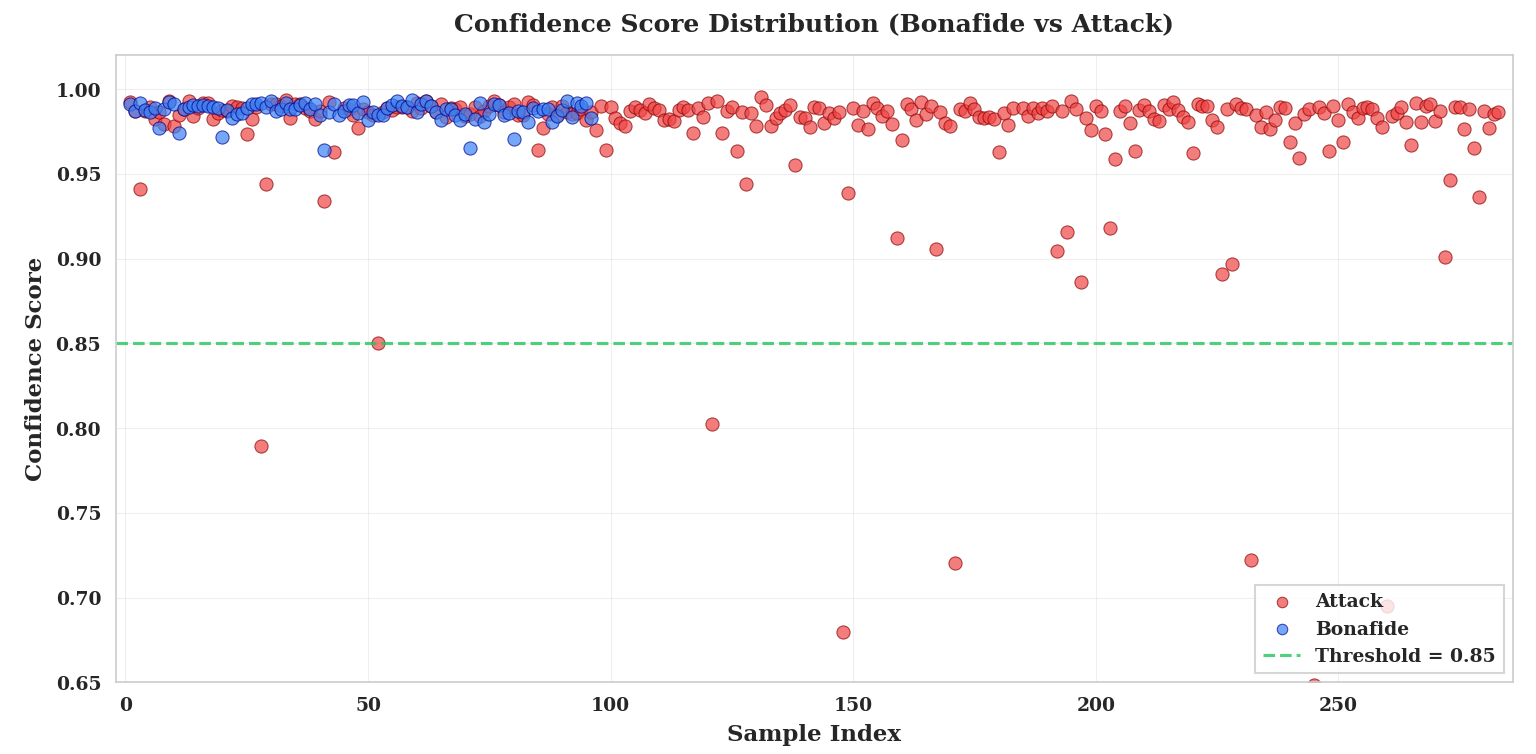} \\
        \scriptsize (e) Chinese2 Local &
        \scriptsize (f) Chinese2 English &
        \scriptsize (g) Persian Local &
        \scriptsize (h) Persian English \\

    \end{tabular}
    \caption{Confidence distributions across templates. English confidence drops in some attack samples; however, confidence alone is unsuitable as a universal detection rule.}
    \label{fig:all_conf_distributions}
\end{figure*}

We first examined whether OCR confidence alone could serve as a direct indicator of forgery. Fig.~\ref{fig:all_conf_distributions} shows the confidence distributions for local and English name fields across all templates. Attack samples often display modest reductions in English confidence due to inpainting, yet the variation in the local script confidence is far less stable. 

This variability prevents the use of a global confidence threshold. Any such threshold would eliminate a large portion of genuine documents, producing an unacceptable false rejection rate. OCR confidence is therefore applied only as a quality control measure for identifying severe print defects such as ink spill, but it is not used directly in the final forensic decision. The classification of a document remains driven entirely by semantic consistency between scripts.

\subsection{Cloud Based OCR versus Offline OCR}

To assess the importance of robust text extraction, we compared Google Cloud Vision with PPOCR (PaddleOCR), a widely used offline multilingual OCR system. The evaluation was conducted on 256 authentic documents where the ground truth name is known.

Under the flexible threshold ($\tau = 2$), Cloud Vision produced only three false mismatches out of 256 documents, corresponding to an error rate of $1.17\%$. In contrast, PPOCR misread the local script or word boundaries in 36 cases, yielding an error rate of $14.06\%$. This large performance deficit reflects the difficulty of handling mixed script layouts and the fine print typical of identity documents. Since the verification stage depends critically on accurate text extraction, the cloud based engine was retained despite its operational cost.

\subsection{Transliteration versus Translation}

The conversion of local script to Romanised form is central to CLV-ID. Two approaches were considered: translation and transliteration. Translation models interpret text semantically, whereas transliteration aims to preserve phonetic form. For names, phonetic accuracy is essential.

\begin{figure}[!t]
\centering
\includegraphics[width=\linewidth]{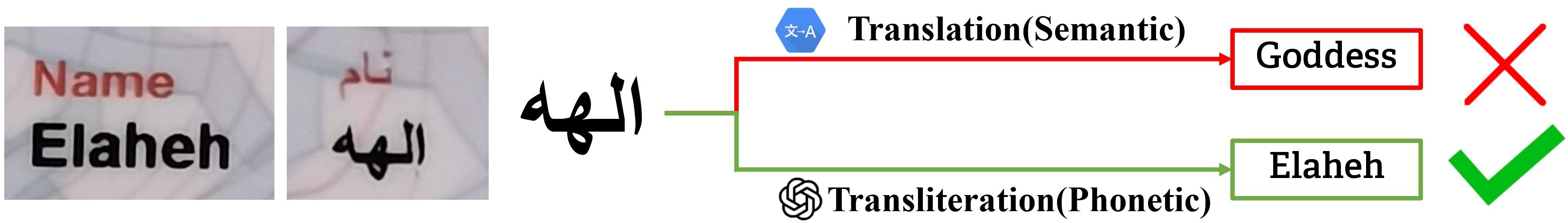}
\caption{Comparison of translation and transliteration for the Persian name ``Elaheh''. Translation produces the semantic meaning ``Goddess'', whereas transliteration preserves the intended phonetic form.}
\label{fig:trans_vs_trans}
\end{figure}

As shown in Fig.~\ref{fig:trans_vs_trans}, the Persian name ``Elaheh'' was translated as ``Goddess'' by a standard translation API (Google Cloud Translation API). This semantic interpretation bears little resemblance to the Romanised form printed on the document and resulted in a large Levenshtein distance. Across the authentic set, translation produced 30 false mismatches out of 256 samples ($11.72\%$).

Replacing translation with a controlled transliteration prompt reduced the error count to three ($1.17\%$). The improvement arises because the language model is instructed to map characters phonetically without attempting semantic reasoning. This confirms that semantic translation is unsuitable for identity verification, whereas stable transliteration is essential for reliable cross-script matching.


\section{Conclusion}
\label{sec:conclusion}
This paper presented CLV-ID, a semantic verification framework for detecting AI-generated text forgery in multilingual identity documents by checking the consistency between local-script identity fields and their Romanised counterparts. Unlike pixel-level forensic methods, CLV-ID operates on cross-script semantic integrity and is therefore able to detect manipulations that remain visually plausible yet become logically inconsistent. Evaluated on 923 samples from four multilingual templates of the FantasyID dataset, CLV-ID achieved 98.37\% accuracy and 1.49\% HTER, substantially outperforming representative pixel-based forensic baselines under diffusion-based text attacks.
The study also highlights an important limitation of the current setting. CLV-ID is applicable only when reliable cross-script redundancy is present, and it is not designed to detect perfectly consistent symmetric manipulations across both scripts. It should therefore be understood strictly as a semantic consistency check that complements, rather than replaces, pixel-level forensic analysis. In addition, the evaluation revealed quality and annotation issues in existing benchmarks, including print artefacts, inconsistent ground truth, and attack cases unrelated to semantic text manipulation.
Overall, the results show that semantic consistency provides a practical and effective forensic signal for multilingual identity verification. Future work should focus on richer multilingual benchmarks, stronger modelling of cross-script consistency, and integration with complementary visual and biometric verification modules for more robust defence against AI-driven document fraud.

\subsection*{Acknowledgments}
\noindent This work was partially supported by Science Academies' Summer Research Fellowship Programme (SRFP) 2025 \& Karnataka Power Transmission Corporation Limited.

{\small
\bibliographystyle{IEEEtran}
\bibliography{references}}

\end{document}